%% file: main.tex
\documentclass[conference]{IEEEtran}
\IEEEoverridecommandlockouts
\usepackage{cite}
\usepackage{amsmath,amssymb,amsfonts}
\usepackage{graphicx}
\usepackage{textcomp}
\usepackage{xcolor}
\usepackage{booktabs,url}

\graphicspath{{figures/}}
\usepackage[caption=false,font=footnotesize]{subfig}
\makeatletter
\newcommand{\figcaptype}{\def\@captype{figure}}
\newcommand{\tabcaptype}{\def\@captype{table}}
  {\renewenvironment{table}[1][]{\def\@captype{table}\centering}{}}{}
\makeatother

\begin{document}

\title{Match Ambiguity as a Pre-Render Warning of Panorama Stitching Failure
    on Retail Shelves}

\author{\IEEEauthorblockN{Jaivardhan Biyani}
    \IEEEauthorblockA{\textit{Independent Researcher}\\
        Chennai, India\\
        jaivardhanbiyani@gmail.com}
    \and
    \IEEEauthorblockN{Nagadevi S}
    \IEEEauthorblockA{\textit{Department of Computing Technologies}\\
        \textit{SRM Institute of Science and Technology, Kattankulathur}\\
        Chennai, India\\
        nagadevs@srmist.edu.in}
}

\maketitle

\input{sections/00_abstract}
\input{sections/01_introduction}

\input{sections/02_related_work}
\input{sections/03_method}
\input{sections/04_results}
\input{sections/05_conclusion}

\bibliographystyle{IEEEtran}
\bibliography{references}

\end{document}

%% file: sections/00_abstract.tex
\begin{abstract}
    Panorama stitching enables reconstruction of entire retail shelves from overlapping images. However, repeated products and fine-grained product-level detail can lead to incorrect image matches that produce seamless but misaligned panoramas, making such failures difficult to detect without a reference panorama. To address this problem, we introduce a five-term confidence heuristic based on signals available before the panorama is rendered and evaluate each signal individually. We apply a stitching pipeline developed on proprietary imagery to the public RemRetail100 v2 dataset, where it fails on 53--76\% of sequences under this domain shift, and use blind human judgments of 207 sequences to evaluate the signals. One of these signals, match ambiguity, which measures whether each image has one clearly best neighbour or two similarly good ones, achieves an area under the ROC curve (AUC) of 0.829, while the remaining signals and their fixed combination contribute little to failure detection. To test this on unseen data, we train a simple failure detector (logistic regression) on these signals using a development set and evaluate it once on a held-out test set, where it achieves an AUC of 0.855. We also compare match ambiguity with three existing failure checks. Checks that rely on how strongly images match rate wrong panoramas as more trustworthy than correct ones on repeated shelves, while a learned image-pair classifier performs about as well as match ambiguity but needs the image pixels and a GPU.
\end{abstract}


%% file: sections/01_introduction.tex
\section{Introduction}
\label{sec:intro}

\begin{figure}[t]
    \centering
    \includegraphics{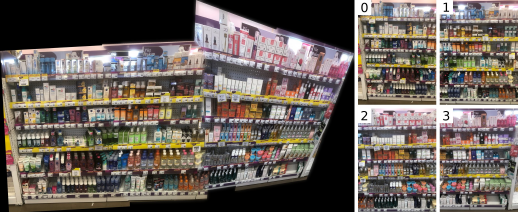}
    \caption{A panorama that looks seamless but is wrong (sequence 037), with its
        four input frames on the right. The matches are strong and the confidence
        score is high ($C=98.95$), yet the frames are placed at the wrong offsets.}
    \label{fig:seq037}
\end{figure}

Panorama stitching is a computer vision framework used to combine multiple overlapping images into a single, wider view of a scene. This framework is especially useful in retail environments, as it enables downstream applications such as inventory tracking and retail analytics, by reconstructing entire shelves from individual images. However, retail imagery is challenging because shelves contain repeated, fine-grained visual structure, including identical products, recurring shelf patterns, price labels, and other local textures, which can make image matches ambiguous and lead to incorrect alignments that remain locally consistent and produce visually seamless panoramas with duplicated, missing, or misplaced regions (Fig.~\ref{fig:seq037}). Such failures are difficult to detect in production, where a correct reference panorama is generally unavailable. Existing image-quality assessment methods evaluate rendered panoramas for visible distortions~\cite{ling2018csc,ullah2020dlnrsiqa}, while approaches for repeated structures typically focus on repairing or filtering the graph of image matches, in which each image is a node and each verified image pair is a link (match graph)~\cite{zach2010loop,cai2023doppelgangers}.
However, a stitching pipeline already computes several quantities before it renders the panorama, and some of them may show whether the result can be trusted.
These signals capture general characteristics of a reliable reconstruction, including ambiguity among competing image matches (graph-level match ambiguity), whether the estimated image transformations remain geometrically reasonable (geometric plausibility), whether all input images are incorporated (coverage), whether the resulting canvas remains reasonably sized (canvas expansion), and the strength of the weakest image-match connection (weakest MST edge).

In this work, we quantify these signals using intermediate quantities available within a feature-based stitching pipeline and examine which of them are associated with stitching correctness. To evaluate these signals without tuning them to the evaluation data, we apply this pipeline, developed on proprietary imagery from five retail stores, to the public RemRetail100~v2 dataset~\cite{oztuner2026retailglue}. The dataset contains a different distribution of retail sequences, including substantial repetition and variation in viewpoint, making it a challenging setting for evaluating failure detection. The pipeline is applied unchanged and without access to human correctness judgments. Under this domain shift, it fails on 53--76\% of sequences. We then judge each panorama by eye, without seeing its confidence score or its dataset split (blind human judgement), and use these judgements to determine which of the pre-render signals correspond to actual failures. The five candidate signals are also combined into a fixed confidence heuristic, which serves as a common score for evaluation rather than as a tuned model.

We therefore investigate whether a stitching system can assess its own reliability before rendering the final panorama. We make the following contributions:
\begin{itemize}
    \item A human-annotated evaluation of five pre-render signals of stitching reliability, using 207 blind judgments of panorama correctness to assess the individual signals and their fixed combination.
    \item An empirical analysis showing that graph-level match ambiguity provides substantially more useful information for failure detection, while the weakest MST edge and distinctiveness of individual feature matches (Lowe ratio) show an inverse relationship with stitching correctness.
    \item An analysis separating match ambiguity from image overlap using an independent overlap estimate, showing that the relationship between match ambiguity and stitching failure persists after accounting for visual overlap.
    \item A held-out failure detector trained on development sequences and evaluated on an unseen test set, demonstrating that pre-render stitching signals can support automated detection of incorrect reconstructions.
    \item A comparison with the stitcher's own pair confidence, a published seam check and a learned image-pair classifier, including their cost, and a pre-registered test on a second, independent stitcher, where match ambiguity did not predict failure.
\end{itemize}

%% file: sections/02_related_work.tex
\section{Related Work}
\label{sec:related}

\textbf{Stitching under repeated structure.}
Feature-based stitching checks each pair of images with
RANSAC~\cite{fischler1981ransac} and builds the panorama from the connected
images in the resulting match graph~\cite{brown2007automatic,opencv_stitcher}.
Repeated patterns break this pairwise step, because a wrong pair can look
correct on its own. Pellikka and Lahtinen~\cite{pellikka2021robust} therefore
keep several candidate registrations per pair and select a consistent set.
RetailGlue~\cite{oztuner2026retailglue} matches whole products instead of local
features, checks each homography, and splits the image graph when these checks
fail. It also introduces RemRetail100 v2, the benchmark used in this work.
Pano360~\cite{zhu2026pano360} aligns all images together in 3D and names
repetitive patterns as a failure case of earlier methods. These methods improve
the stitcher. In contrast, we keep the stitcher fixed and ask whether its result
can be trusted.

\textbf{Quality assessment of stitched images.}
Full-reference metrics need a reference panorama, which is rarely
available~\cite{ling2018csc}. No-reference methods find visible artefacts in the
rendered panorama, such as ghosting, broken structure and
blur~\cite{ling2018csc,ullah2020dlnrsiqa}. For retail, Uzay
et~al.~\cite{uzay2024retail} compare product detections on the panorama with
those on the individual frames. Panorama Inspector~\cite{islek2024panorama} finds
errors along the seams, and we use its published rule as a baseline. All of
these methods work on rendered pixels, after the costly warp-and-blend stage.
However, a panorama with an image in the wrong position can still be seamless.

\textbf{Repeated structure in geometric vision.}
Structure from motion has long dealt with repeated structure, by rejecting
inconsistent image pairs with loop constraints~\cite{zach2010loop}, by checking
the consistency of the view graph~\cite{wilson2013network,manam2026viewgraph},
or by detecting wrong reconstructions afterwards~\cite{heinly2014duplicate}.
Doppelgangers~\cite{cai2023doppelgangers} and
Doppelgangers++~\cite{xiangli2025doppelgangers} train a classifier that removes
image pairs showing similar-looking but different surfaces, and we use the
latter as a learned baseline. These methods repair the graph rather than
estimate how far the result can be trusted. In visual place recognition, Zaffar
et~al.~\cite{zaffar2024uncertainty} note that the ratio between the first and
second nearest-neighbour distances, as in Lowe's ratio
test~\cite{lowe2004sift}, is a simple and competitive estimate of matching
uncertainty.

\textbf{Positioning.}
Our match ambiguity term applies this first-to-second ratio to a whole sequence,
using verified pair scores instead of descriptors. To our knowledge, no prior
stitching work evaluates match-graph statistics as a reference-free, pre-render
predictor of whole-panorama failure. The closest work, by Hsieh
et~al.~\cite{hsieh2022error}, checks a two-image stitch before blending, but
targets corrupted input images and does not use the match graph.

%% file: sections/03_method.tex
\section{Methodology}
\label{sec:method}

\subsection{Stitching pipeline}\label{sec:pipeline}
The pipeline comprises the following stages:
\begin{itemize}
    \item \textbf{Matching:} ASLFeat~\cite{luo2020aslfeat} features are extracted from each image, and each image is matched against every other image in both directions, using Lowe's ratio test~\cite{lowe2004sift} with a threshold of 0.70 and a mutual cross-check.
    \item \textbf{Geometric verification:} RANSAC~\cite{fischler1981ransac} estimates a homography for each directed pair. Each pair receives a score equal to the number of inliers multiplied by the inlier ratio (\textit{inliers $\times$ inlier ratio}). Pairs with fewer than 10 inliers are discarded.
    \item \textbf{Match graph and tree:} The remaining pairs form a graph in which images are nodes and pairs are edges weighted by their scores, and the largest connected group of images is kept. The anchor image is the one with the smallest maximum graph distance to the others. A maximum spanning tree (MST) over the pair scores decides which image links are used.
    \item \textbf{Rendering:} Homographies are chained along the MST from the anchor, the panorama is levelled, and the images are combined with multi-band blending~\cite{burt1983multiresolution}.
\end{itemize}

\subsection{Pre-render Confidence Heuristic}\label{sec:heuristic}
The pipeline produces a confidence score between 0 and 100 after the match graph
and homographies are known, but before the warp-and-blend stage. A hard-failure
gate first sets the score to zero if fewer than two images are placed or
coverage falls below 0.5, if any homography breaks fixed geometric limits, if any
MST edge falls below the minimum score, or if the canvas is 8 or more times the
source area. Otherwise, five terms are combined as
\begin{equation}
    C = 100\cdot G^{0.35} W^{0.25} V^{0.20} A^{0.10} K^{0.10}.
    \label{eq:score}
\end{equation}
\begin{itemize}
    \item \textbf{Geometric plausibility (\(G\)):} how reasonable the per-image homographies are, from area ratio, edge-length ratio and projective distortion.
    \item \textbf{Weakest MST edge (\(W\)):} the weakest MST edge score divided by the median MST edge score, mapped to five levels from 1.0 down to 0.1.
    \item \textbf{Image coverage (\(V\)):} the fraction of input images placed, mapped to 1.0 when at least 95\% are placed and lower values below that.
    \item \textbf{Match ambiguity (\(A\)):} for each image with at least two candidate neighbours (pair score of at least 10), the ratio between the second-best and best pair scores,
          \begin{equation}
              r_i = s_i^{(2)} / s_i^{(1)}.
              \label{eq:ratio}
          \end{equation}
          A ratio close to 1 means that the image has two similarly good neighbours, so its placement is ambiguous. The mean ratio \(\bar r\) is mapped to five levels: \(A=1.00\) for \(\bar r\le0.40\), 0.90 up to 0.60, 0.75 up to 0.80, 0.60 up to 0.90, and 0.40 above 0.90.
    \item \textbf{Canvas expansion (\(K\)):} the size of the panorama canvas relative to the total source-image area.
\end{itemize}

\subsection{Dataset}
We use the public RemRetail100 v2 benchmark~\cite{oztuner2026retailglue}
(CC BY-NC 4.0), which contains 253 retail sequences with 2--13 images each.
After removing eight duplicate sequences, the 245 unique sequences were split
into development (DEV, 172) and test (TEST, 73) sets, stratified by length.
Sequences with only two images were not used, because they offer no choice of
neighbour and match ambiguity cannot be computed. This left 207 sequences, 145
in DEV and 62 in TEST. These form a core group of 119 sequences with five or
more images, and a secondary group of 88 sequences with three or four images.
The core group was labelled first, and the analysis plan for the held-out
detector was fixed in writing before the secondary group was labelled
(Table~\ref{tab:labels}).

\input{tables/labels_summary}
\subsection{Experimental Protocol}\label{sec:protocol}
\begin{itemize}
    \item \textbf{Blind stitching:} The pipeline, developed on proprietary imagery, was applied to the benchmark unchanged. The score had been looked at informally on RemRetail100 v2 before this study, but none of its constants were changed after that.
    \item \textbf{Human evaluation:} The first author judged each panorama as correct, wrong or unclear against its input frames, without seeing the confidence score, its terms, the gate outcome or the dataset split. All 21 unannounced repeats received the same judgement both times. Two months later, 36 wrong panoramas were shown again among new ones and all 36 kept their verdict.
    \item \textbf{Evaluation:} Each confidence term and the fixed heuristic were compared with the human labels using the area under the ROC curve (AUC), with 95\% intervals from a cluster bootstrap. The pre-registered detectors were fitted on DEV and applied once to TEST. All other analyses are reported as exploratory.
\end{itemize}

\subsection{Baselines}\label{sec:baselines}
Each baseline was specified in writing before it was computed, but after the
pre-registered evaluation, so its TEST results are post hoc.
\begin{itemize}
    \item \textbf{OpenCV stitcher confidence:} \(c_{ij} = n^{\mathrm{in}}_{ij} / (8 + 0.3\, n^{\mathrm{m}}_{ij})\)~\cite{brown2007automatic,opencv_stitcher}, computed for every MST edge, with the lowest value as the panorama score.
    \item \textbf{Seam check:} the published rule of Panorama Inspector~\cite{islek2024panorama}, without tuning, scored as the total size of the error regions. It needs a rendered panorama, which exists for 197 of the 207 sequences.
    \item \textbf{Learned pair check:} the published Doppelgangers++ checkpoint~\cite{xiangli2025doppelgangers}, run on each MST edge in both image orders, with the lowest pair probability as the panorama score.
    \item \textbf{Ambiguity with Doppelgangers++:} the average of each panorama's two ranks, with no weights fitted.
\end{itemize}

\subsection{Second stitcher}\label{sec:second}
To test whether the results depend on our pipeline, we repeated the evaluation
with the OpenCV stitching pipeline~\cite{opencv_stitcher} (version 5.0.0, SIFT
features~\cite{lowe2004sift}, the same 0.70 ratio threshold). Match ambiguity was
computed from OpenCV's own pairwise matches. The analysis plan was committed
before any panorama was labelled. The 129 rendered panoramas and 20 unannounced
repeats were shuffled and judged in the same way, and 18 of the 20 repeats
received the same judgement (Cohen's kappa 0.78). The primary label counts every
wrong panorama as a failure. A secondary label, also fixed in advance, does not
count a panorama as a failure when its only problem is that frames were left out.

%% file: tables/labels_summary.tex
\begin{table}[t]
\centering
\caption{Human labels for each group and split.}
\label{tab:labels}
\begin{tabular*}{\columnwidth}{@{\extracolsep{\fill}}lcccc@{}}
\toprule
 & \multicolumn{2}{c}{Core} & \multicolumn{2}{c}{Secondary} \\
\cmidrule(lr){2-3}\cmidrule(l){4-5}
 & DEV & TEST & DEV & TEST \\
\midrule
Sequences    & 83 & 36 & 62 & 26 \\
Correct      & 20 & 11 & 29 & 10 \\
Wrong        & 63 & 25 & 33 & 16 \\
Failure rate & 0.759 & 0.694 & 0.532 & 0.615 \\
\bottomrule
\end{tabular*}
\end{table}

%% file: sections/04_results.tex
\section{Results}
\label{sec:results}

\begin{figure}[t]
    \centering
    \includegraphics{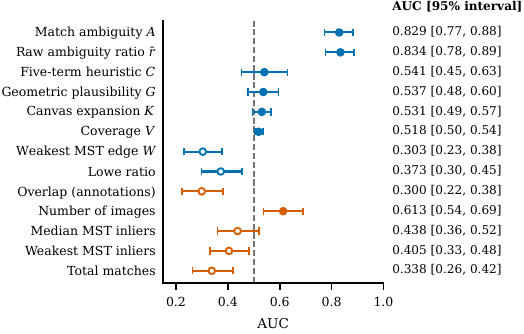}
    \caption{How well each signal separates wrong from correct panoramas, on all
        207 sequences. Blue: confidence terms. Orange: simple baselines. Hollow
        markers rate wrong panoramas as more trustworthy. The dashed line is chance.}
    \label{fig:forest}
\end{figure}

\begin{figure*}[t]
    \centering
    \subfloat[]{\includegraphics{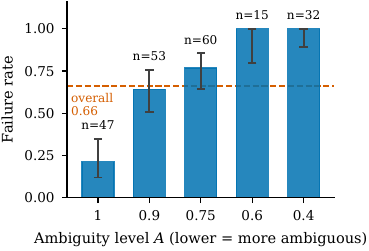}\label{fig:ambrate}}\hfill
    \subfloat[]{\includegraphics{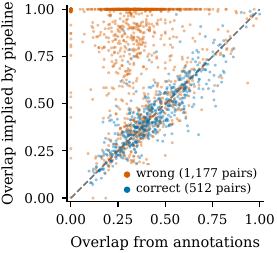}\label{fig:overlap}}\hfill
    \subfloat[]{\includegraphics{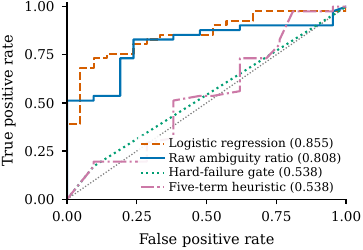}\label{fig:roc}}
    \caption{(a) Failure rate at each ambiguity level, with the number of
        sequences above each bar. (b) Overlap of neighbouring frames, from the
        annotations and as implied by the pipeline. The two agree for correct
        panoramas but not for wrong ones. (c) ROC curves of the four detectors on
        TEST, with each AUC in brackets.}
    \label{fig:signals}
\end{figure*}

\subsection{Evaluation of the confidence terms}
Fig.~\ref{fig:forest} shows how well each confidence term separates correct
from wrong panoramas.
\begin{itemize}
    \item \textbf{Match ambiguity:} Match ambiguity is the only term that clearly
          separates correct from wrong panoramas, with an AUC of 0.829. Its AUC
          stays at a similar level in DEV and TEST, in the core and secondary
          groups, and at every sequence length, and the failure rate rises
          steadily as ambiguity increases (Fig.~\ref{fig:ambrate}).
    \item \textbf{Geometric terms:} Geometric plausibility, canvas expansion and
          coverage perform close to chance. In repeated scenes, a wrong placement
          can still be geometrically reasonable.
    \item \textbf{Match strength:} The weakest MST edge and the Lowe ratio rank
          failed panoramas as more trustworthy than correct ones. When many images
          contain the same products, a wrong image pair can be supported by as
          many strong matches as a correct one.
    \item \textbf{Combined heuristic:} The five-term heuristic performs close to
          chance (AUC 0.541), because its fixed weights combine the one
          informative term with four uninformative ones.
    \item \textbf{Input order:} Shuffling the order of the input images leaves
          the spanning tree unchanged. The result changed only in 22 of the 207
          sequences, where two images tied as the best anchor and the shuffle
          picked the other one.
\end{itemize}

\input{tables/ambiguity_checks}

\subsection{Match ambiguity and overlap}
We then checked whether match ambiguity only reflects the length of a sequence
or how much its images overlap (Table~\ref{tab:ambchecks}). These checks are
exploratory.
\begin{itemize}
    \item \textbf{Independent overlap:} Match ambiguity is only weakly related to
          overlap estimated from the human annotations, and it still separates
          correct from wrong panoramas in the third of sequences with the least
          overlap (AUC 0.850). Adding ambiguity to a model that already uses
          overlap improves it far more than the reverse.
    \item \textbf{Pipeline-derived overlap:} Overlap computed from the pipeline's
          own homographies predicts failure with an AUC of 0.941. However, this is
          a symptom of the failure itself. A wrong registration can stack frames on
          top of each other, which makes the implied overlap very high. No correct
          sequence has an MST edge with an implied overlap above 0.99, while about
          half of the wrong sequences do (Fig.~\ref{fig:overlap}).
\end{itemize}

\begin{table}[t]
    \centering
    \caption{Pre-registered detectors, fitted on DEV (145 sequences) and
        tested once on TEST (62).}
    \label{tab:detectors}
    \begin{tabular*}{\columnwidth}{@{\extracolsep{\fill}}lcccc@{}}
        \toprule
        Detector              & AUC            & 95\% interval   & Precision & Recall \\
        \midrule
        Logistic regression   & \textbf{0.855} & [0.750, 0.941] & 0.829 & 0.829 \\
        Raw ambiguity ratio   & 0.808          & [0.684, 0.910] & 0.861 & 0.756 \\
        Hard-failure gate     & 0.538          & [0.450, 0.619] & 0.778 & 0.171 \\
        Five-term heuristic   & 0.538          & [0.381, 0.693] & 0.724 & 0.512 \\
        \bottomrule
    \end{tabular*}
\end{table}

\begin{table}[t]
    \centering
    \caption{Operating points on TEST, with the threshold fixed on DEV for a
        target precision (exploratory).}
    \label{tab:operating}
    \begin{tabular*}{\columnwidth}{@{\extracolsep{\fill}}lcccc@{}}
        \toprule
        Detector      & Target & Precision & Recall & Sent to review \\
        \midrule
        Logistic      & 90\%   & 0.868     & 0.805  & 61.3\%         \\
        Logistic      & 80\%   & 0.833     & 0.854  & 67.7\%         \\
        Raw ambiguity & 90\%   & 0.871     & 0.659  & 50.0\%         \\
        Raw ambiguity & 80\%   & 0.810     & 0.829  & 67.7\%         \\
        \bottomrule
    \end{tabular*}
\end{table}

\subsection{Failure detection}
Table~\ref{tab:detectors} compares the four detectors fixed in the analysis
plan. Each was fitted on DEV and applied once to TEST (Fig.~\ref{fig:roc}).
\begin{itemize}
    \item \textbf{Held-out detector:} The logistic detector, which combines the
          five terms with the Lowe ratio and the number of frames, reaches the
          highest AUC on TEST (0.855). The raw ambiguity ratio alone comes close,
          and their intervals overlap. Both are clearly above the fixed heuristic
          and the hard-failure gate.
    \item \textbf{Which features matter:} In an exploratory feature ablation with
          cross-validation on DEV, ambiguity alone reaches a higher AUC than the
          other six features combined (Table~\ref{tab:ablation}).
    \item \textbf{Operating points:} In practice, a detector sends panoramas
          above a threshold to manual review. With the threshold fixed on DEV,
          both detectors catch most wrong panoramas on TEST while sending about
          half to two thirds of all panoramas to review (Table~\ref{tab:operating}).
          This analysis is exploratory.
    \item \textbf{Hard-failure gate:} The gate is precise but rarely fires. It
          catches only about one in five wrong panoramas.
    \item \textbf{Controlled corruption:} A pre-registered experiment added a
          visually similar shelf frame to each held-out sequence and recorded
          whether the pipeline's output changed. In this experiment, match
          ambiguity reached an AUC of 0.852. However, among sequences whose
          original panorama was judged correct, almost no run failed, so most
          failures came from sequences that were already wrong. Because of this
          confound, we do not use the experiment as evidence for the detector.
\end{itemize}

\input{tables/feature_ablation}

\input{tables/baselines_combined_col}

\subsection{Comparison with other failure signals}\label{sec:comparison}
Table~\ref{tab:baselines_col} compares match ambiguity with the baselines of
Sec.~\ref{sec:baselines}.
\begin{itemize}
    \item \textbf{Stitcher confidence and seam check:} Both rank failed panoramas
          as more trustworthy than correct ones, like the weakest MST edge. The
          seam check flags 194 of the 197 panoramas, including all 70 correct
          ones, because shelf images contain many sharp edges. Its rule was
          transferred without tuning, so this shows that the rule does not suit
          shelf panoramas, not that the method fails in general.
    \item \textbf{Learned pair check:} Doppelgangers++ performs about as well as
          match ambiguity, and the interval of their difference includes zero.
          However, match ambiguity reuses the stitcher's own match scores and takes
          about 0.01~ms per panorama on a CPU, while Doppelgangers++ needs the image
          pixels and a GPU and takes about 1.3~s.
    \item \textbf{Ambiguity with Doppelgangers++:} Averaging their ranks gives
          the highest AUC. However, this combination was chosen after the main
          analysis, so it remains exploratory.
\end{itemize}

\input{tables/second_stitcher}

\subsection{Second stitcher}
Table~\ref{tab:second} shows the pre-registered results for the second
stitcher.
\begin{itemize}
    \item \textbf{Failures of the second stitcher:} OpenCV refused to stitch 77
          of the 207 sequences. Of the 113 panoramas judged correct or wrong, 100
          were wrong, and most of them left out frames that OpenCV could not
          connect. All 16 panoramas judged ``can't tell'' had collapsed during bundle
          adjustment. Our pipeline, in comparison, placed every input image in 202 of
          the 207 sequences.
    \item \textbf{Primary result:} Match ambiguity did not predict failure. Its
          AUC is below 0.5 and its interval includes chance, so the pre-registered
          hypothesis is not supported.
    \item \textbf{Secondary result:} When left-out frames alone are not counted
          as failures, match ambiguity is above chance, but Doppelgangers++ is
          higher.
\end{itemize}
These results show that the usefulness of match ambiguity depends on the
stitcher. Our pipeline places almost every image, so its failures are images
placed in the wrong position among similar-looking products, which is the case
match ambiguity was designed for. OpenCV fails mostly in other ways, by leaving
images out or by collapsing the panorama.

%% file: tables/ambiguity_checks.tex
\begin{table}[t]
\centering
\caption{Further checks of match ambiguity (exploratory).}
\label{tab:ambchecks}
\begin{tabular*}{\columnwidth}{@{\extracolsep{\fill}}lcccc@{}}
\toprule
Images per sequence & 3 & 4 & 5--6 & 7 or more \\
AUC & 0.813 & 0.875 & 0.797 & 0.890 \\
\midrule
\multicolumn{4}{@{}l}{AUC in the third of sequences with least overlap} & 0.850 \\
\multicolumn{4}{@{}l}{Correlation with overlap} & $-0.310$ \\
\multicolumn{4}{@{}l}{Model gain from adding ambiguity to overlap$^{*}$} & 49.35 \\
\multicolumn{4}{@{}l}{Model gain from adding overlap to ambiguity$^{*}$} & 6.10 \\
\bottomrule
\multicolumn{5}{@{}l}{\footnotesize $^{*}$Drop in deviance; $p=2\times10^{-12}$ and $p=0.014$.}
\end{tabular*}
\end{table}

%% file: tables/feature_ablation.tex
\begin{table}[t]
\centering
\caption{Which features carry the logistic detector (DEV cross-validation, exploratory).}
\label{tab:ablation}
\begin{tabular*}{\columnwidth}{@{\extracolsep{\fill}}lcc@{}}
\toprule
Features used & AUC & SD \\
\midrule
All seven features             & 0.894 & 0.055 \\
All except ambiguity           & 0.806 & 0.083 \\
Match ambiguity $A$ alone      & 0.835 & 0.067 \\
\midrule
\multicolumn{3}{@{}l}{\emph{Each other feature alone}} \\
\quad Weakest MST edge $W$     & 0.687 & 0.094 \\
\quad Number of images         & 0.648 & 0.111 \\
\quad Lowe ratio               & 0.628 & 0.096 \\
\quad Geometric plausibility $G$ & 0.554 & 0.066 \\
\quad Canvas expansion $K$     & 0.539 & 0.042 \\
\quad Coverage $V$             & 0.521 & 0.020 \\
\bottomrule
\end{tabular*}
\end{table}

%% file: tables/baselines_combined_col.tex
\begin{table}[t]
\centering
\caption{Match ambiguity against the baselines: AUC with 95\% interval.
(inv): rates wrong panoramas as more trustworthy. $^{\dagger}$Computed after
the pre-registered evaluation.}
\label{tab:baselines_col}
\setlength{\tabcolsep}{3pt}
\begin{tabular*}{\columnwidth}{@{\extracolsep{\fill}}lcc@{}}
\toprule
Signal & DEV (145) & TEST (62) \\
\midrule
Match ambiguity $A$          & 0.835 {\scriptsize [0.770, 0.895]} & 0.815 {\scriptsize [0.700, 0.908]} \\
Lowe ratio (inv)             & 0.372 {\scriptsize [0.281, 0.469]} & 0.382 {\scriptsize [0.246, 0.531]} \\
OpenCV confidence (inv)      & 0.389 {\scriptsize [0.299, 0.479]} & 0.323$^{\dagger}$ {\scriptsize [0.197, 0.468]} \\
Doppelgangers++              & 0.854 {\scriptsize [0.790, 0.914]} & 0.875$^{\dagger}$ {\scriptsize [0.785, 0.949]} \\
Ambiguity + Doppelgangers++  & 0.911 {\scriptsize [0.861, 0.953]} & 0.899$^{\dagger}$ {\scriptsize [0.813, 0.965]} \\
\midrule
\multicolumn{3}{@{}l}{\emph{Sequences with a rendered panorama}} \\
Seam check (inv)             & 0.353 {\scriptsize [0.262, 0.451]} & 0.247$^{\dagger}$ {\scriptsize [0.131, 0.372]} \\
Match ambiguity $A$          & 0.843 {\scriptsize [0.775, 0.900]} & 0.848$^{\dagger}$ {\scriptsize [0.742, 0.930]} \\
\bottomrule
\end{tabular*}
\end{table}

%% file: tables/second_stitcher.tex
\begin{table}[t]
\centering
\caption{Second stitcher (OpenCV), pre-registered: AUC with 95\% interval.}
\label{tab:second}
\begin{tabular*}{\columnwidth}{@{\extracolsep{\fill}}lccc@{}}
\toprule
Label & Failures & Ambiguity & Doppelgangers++ \\
\midrule
Primary   & 100 of 113 & 0.443 {\scriptsize [0.295, 0.589]} & 0.587 {\scriptsize [0.444, 0.723]} \\
Secondary & 39 of 111  & 0.675 {\scriptsize [0.567, 0.775]} & 0.831 {\scriptsize [0.739, 0.915]} \\
\bottomrule
\end{tabular*}
\end{table}

%% file: sections/05_conclusion.tex
\section{Conclusion}
\label{sec:conclusion}
In this work, we investigated whether a multi-image stitching system can predict its own failures before rendering the final panorama. We developed a five-term confidence heuristic and applied the stitching pipeline, unchanged, to the public RemRetail100 v2 benchmark, which represents a domain shift from the proprietary imagery used during development. Blind human judgements of the resulting panoramas showed that match ambiguity was the most informative signal, with an AUC of 0.829. Geometric plausibility provided little information, and signals based on match strength, such as the weakest MST edge, rated wrong panoramas as more trustworthy than correct ones. The link between match ambiguity and failure was not explained by image overlap. Because match ambiguity needs no reference image and is available before rendering, it can flag uncertain panoramas in a deployed system. A simple failure detector trained on the development set reached an AUC of 0.855 on held-out sequences. A learned image-pair classifier performed about as well as match ambiguity on our pipeline, at a far higher cost. However, on a second stitcher, match ambiguity did not predict failure in a pre-registered test.

Several limitations constrain these findings. The evaluation used a single dataset, match ambiguity was useful for only one of the two stitchers tested, and the correctness labels were provided by a single annotator. The held-out test set was small, and several of the analyses were exploratory rather than pre-registered.

Future work should evaluate match ambiguity across additional datasets and stitching pipelines, with independently annotated data and prospective evaluation. The rule that flags an MST edge with an implied overlap above 0.99 should also be tested in a separate pre-registered experiment. Overall, the results indicate that, for pipelines like ours, the ambiguity of image correspondences is a more useful basis for pre-render confidence estimation than geometric plausibility alone.